\documentclass[10pt,twocolumn,letterpaper]{article}

\usepackage[pagenumbers]{cvpr}

\usepackage[T1]{fontenc}
\usepackage{array}
\usepackage{mathtools}
\usepackage{microtype}

\usepackage{placeins}
\usepackage{stfloats}

\newcommand{\algtext}{RADAR-Fuse}
\DeclareRobustCommand{\algfullname}{Reliability-Aware Disagreement for Aligned Routing and Fusion}
\DeclareRobustCommand{\algname}{\mbox{\textsc{\algtext}}}
\DeclareRobustCommand{\algnameplain}{\mbox{\algtext}}

\definecolor{cvprblue}{rgb}{0.21,0.49,0.74}
\usepackage[breaklinks,colorlinks,allcolors=cvprblue]{hyperref}

\title{\algnameplain{}: Beyond Ensemble Consensus via Disagreement-Aware Fusion of Pathology Foundation Models}
\author{{\fontsize{11}{13}\selectfont Yekai Shen$^{1,*}$, Yuqian Wang$^{1,*}$, Zishun Liao$^{1}$, Wenting Chen$^{2}$,}\\[-1pt]
{\fontsize{11}{13}\selectfont Qingsong Yao$^{3,\dagger}$, S. Kevin Zhou$^{1,4,5,\dagger}$, Rui Yan$^{1,4,5,\dagger}$}\\[2pt]
\begin{minipage}{0.95\textwidth}
\centering\normalsize
$^{1}$University of Science and Technology of China\quad $^{2}$Stanford University\quad $^{3}$Renmin University of China\\[2pt]
$^{4}$School of Biomedical Engineering, Division of Life Sciences and Medicine,\\
University of Science and Technology of China (USTC), Hefei, Anhui, China\\[2pt]
$^{5}$Center for Medical Imaging, Robotics, Analytic Computing and Learning (MIRACLE),\\
Suzhou Institute for Advanced Research, USTC, Suzhou, Jiangsu, China\\[3pt]
$^{*}$These authors contributed equally.\quad $^{\dagger}$Corresponding authors: Qingsong Yao, S. Kevin Zhou, and Rui Yan.
\\[1pt]
{\small\ttfamily qingsongyao@ruc.edu.cn\quad skevinzhou@ustc.edu.cn\quad yanrui@ustc.edu.cn}
\end{minipage}}

\begin{document}
\raggedbottom
\maketitle
\begin{abstract}
\let\algname\algnameplain
Pathology foundation models (PFMs) learn different representations of the same tissue, offering complementary information for whole-slide prediction. Output averaging leaves local differences between expert responses implicit, while heterogeneous feature spaces hinder patch-level feature fusion. 
We propose \algfullname{} (\algname{}), a patch-level multi-PFM fusion framework. Prototype-guided semantic alignment matches cross-model prototypes and uses their intersecting patches as shared semantic anchors, establishing a common space for local feature fusion. A soft router jointly leverages aligned embeddings, local predictive disagreement, and WSI-level expert reliability context to assign patch-specific expert contributions. A unified multiple instance learning predictor then aggregates the fused patch representations into a slide-level prediction. We evaluate \algname{} on ten TCGA classification tasks, the EBRAINS official split, and six survival prediction tasks. It improves balanced accuracy over output ensembling on eight of ten TCGA tasks, achieves a 1.27-percentage-point gain on EBRAINS, and increases mean C-index from 0.640 to 0.661 across six survival tasks. Matched ablations support the benefits of semantic alignment and the joint use of reliability and disagreement.
More broadly, our work highlights a general paradigm in computational pathology: aligning shared semantics while exploiting reliable local disagreement to enable adaptive collaboration among heterogeneous PFMs.
\end{abstract}


\section{Introduction}

\begin{figure*}[!tbp]
\centering
\includegraphics[width=0.99854121\linewidth]{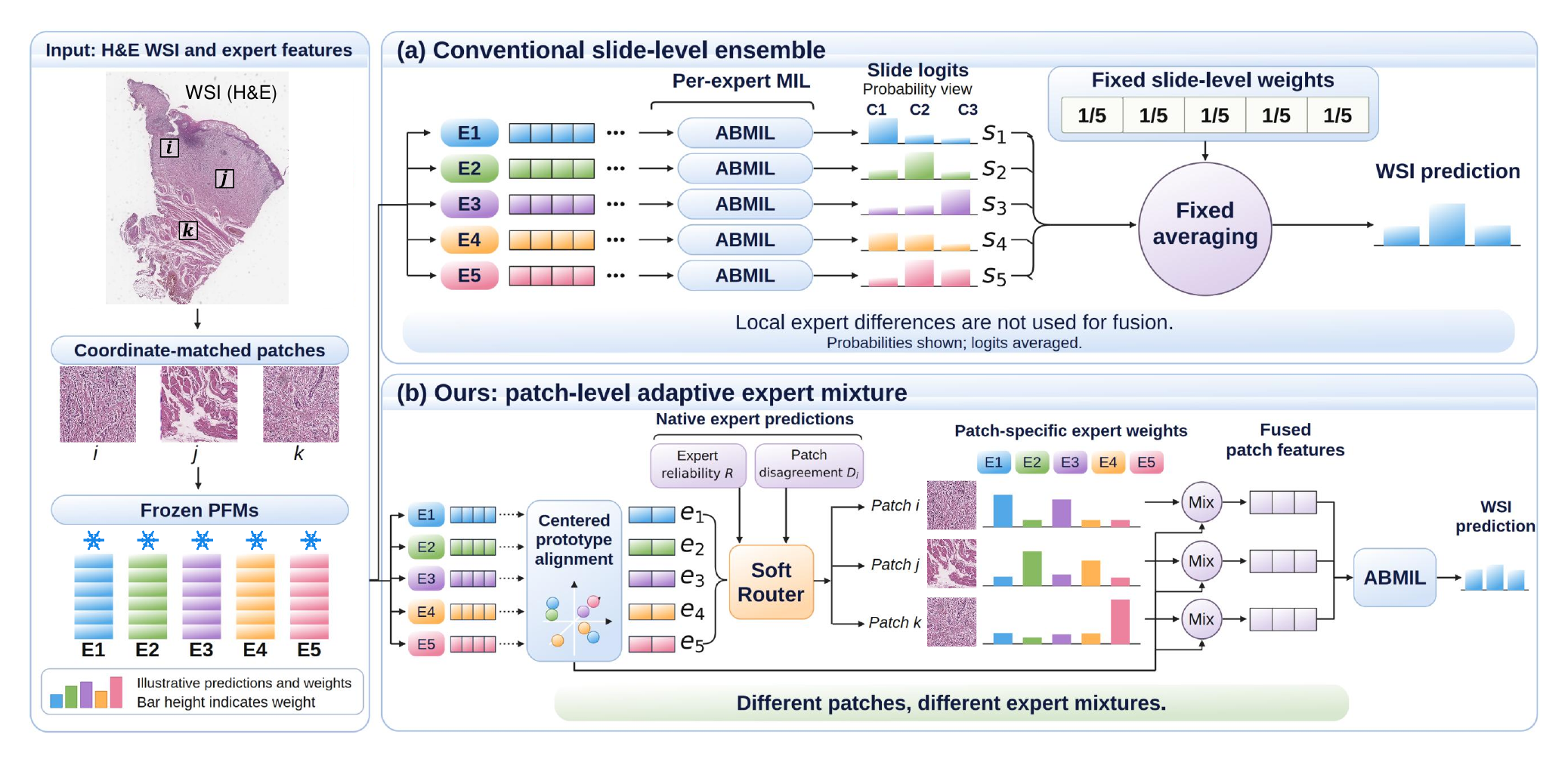}
\caption{\textbf{From output averaging to patch-adaptive expert mixtures.} Conventional ensembling combines independently learned slide outputs with fixed coefficients. \algname{} aligns matched PFM embeddings and learns expert proportions for each patch using local disagreement within a slide-level reliability context.}
\label{fig:1}
\end{figure*}

Pathology foundation models (PFMs) learn transferable tissue patch representations through large-scale pretraining \cite{conch,uni,gigapath,h0,virchow2}. Combined with multiple instance learning (MIL), these representations support whole-slide image (WSI) analysis \cite{abmil,clam,transmil}. Differences in training data, model architectures, and learning objectives can lead PFMs to respond differently to the same tissue. Multiple PFMs therefore offer complementary sources of information, but the benefit of combining them depends on how their differences are used at specific tissue locations.

Combining PFMs requires compatible representations and a rule for assigning local contributions. Equal feature dimensions need not encode corresponding tissue content. ELF integrates PFM features into unified slide representations \cite{elf}, FM2 disentangles and aligns consensus and divergence features \cite{fm2}, and FFM-CP connects backbone spaces through orthogonal mapping and graph interactions \cite{ffmcp}. FuseCPath uses cluster-level re-embedding and attention \cite{fusecpath}, while AdaFusion derives expert or channel weights from tile features \cite{adafusion}. We examine whether predictive differences at matched patches can explicitly guide expert contributions after alignment.

Local predictive disagreement offers a cue for this decision. In pathology, an expert's departure from the average response may reveal local evidence that is underrepresented in the mean prediction. Predictive uncertainty and calibration studies distinguish response variation from reliable confidence \cite{deep_ensembles,kendall,calibration}; using disagreement therefore requires context about its source. We combine WSI-level expert reliability with local disagreement, allowing fusion to consider both an expert's overall predictive performance and its response at the current tissue location.


We introduce \algfullname{} (\algname{}), a patch-level fusion framework for multiple PFMs. Prototype-guided semantic alignment first establishes a common interface for heterogeneous representations by aggregating patches into tissue-pattern prototypes as structural references, using intersecting retrieved patch coordinates as shared semantic anchors to connect prototypes across experts, and applying prototype-level and matched-patch constraints to align representations at corresponding locations for fusion. BBuilding on this shared space, a soft router leverages local predictive disagreement while accounting for WSI-level expert reliability to assign patch-specific expert weights. The resulting weighted embeddings at each location form a WSI-level representation bag, which is processed by a unified MIL predictor pretrained on aligned features from different experts. By integrating expert information before cross-patch aggregation, \algname{} enables different tissue regions within the same WSI to adaptively leverage different combinations of experts.

We evaluate \algname{} on pathology classification and survival prediction tasks, comparing it with single-PFM models, output ensembles, and a simple MoE. Ablation studies, expert-subset comparisons, and spatial analyses further examine its effectiveness and behavior. Our contributions are threefold:
(1) \textbf{Prototype-Guided Semantic Alignment}: A multi-PFM alignment strategy that uses intersecting patch coordinates as shared semantic anchors to enable location-matched feature fusion.
(2) \textbf{Reliability-Aware Disagreement Modeling}: A mechanism that leverages WSI-level expert reliability to interpret patch-level predictive disagreement and identify potentially complementary expert responses.
(3) \textbf{Disagreement-Aware Adaptive Fusion}: A soft routing mechanism that converts local disagreement and expert reliability into patch-specific expert weights, enabling adaptive feature fusion before unified MIL aggregation.



\section{Related work}

\subsection{Pathology foundation models and multi-model integration}

Self-supervised methods such as DINO and DINOv2 learn transferable visual features \cite{dino,dinov2}; CTransPath and HIPT adapt pretraining to pathology tiles and hierarchical WSIs \cite{ctranspath,hipt}. CONCH learns image-text representations \cite{conch}, UNI develops general-purpose pathology features \cite{uni}, and GigaPath learns from whole-slide data \cite{gigapath}. Virchow, H-optimus-0, and Virchow2 further expand pathology encoders \cite{virchow,h0,virchow2}. TITAN extends multimodal pretraining to slide representations \cite{titan}.

Attention-based MIL aggregates instances with learned weights \cite{abmil}. CLAM adds instance clustering \cite{clam}; DSMIL, TransMIL, and DTFD-MIL develop dual-stream, correlated-instance, and feature-distillation aggregation \cite{dsmil,transmil,dtfd}. Multi-PFM fusion combines separately pretrained representations, either after slide prediction or before MIL. Deep ensembles combine independently trained predictors \cite{deep_ensembles}. We study coordinate-matched fusion before shared MIL aggregation.

\subsection{Multi-model representation alignment}

Existing methods align representations through multi-view correlation \cite{dcca}, representational similarity \cite{cka}, shared-private decomposition \cite{dsn}, prototype learning \cite{swav}, and variance-covariance or cross-correlation constraints \cite{vicreg,barlow}. However, heterogeneous PFM patch embeddings lack explicit cross-model semantic correspondences, making direct patch-level alignment challenging. We address this by using prototype matching and intersecting patch coordinates as shared semantic anchors for local alignment and fusion.


\subsection{Expert routing and disagreement modeling}

Learned gating originates in adaptive mixtures of local experts \cite{jacobs_moe}. Sparse MoE and Switch Transformers route inputs to selected experts \cite{sparse_moe,switch}, while Soft MoE uses differentiable token-to-slot assignments \cite{soft_moe}. Deep ensembles and Bayesian models study predictive uncertainty \cite{deep_ensembles,kendall}; calibration addresses the relationship between confidence and correctness \cite{calibration}. Deep mutual learning couples predictive distributions \cite{deep_mutual_learning}. We use local disagreement with WSI-level reliability to route aligned tissue features.



\section{Method}

\subsection{Problem setup and overview}

\begin{figure*}[!t]
\centering
\includegraphics[width=\linewidth]{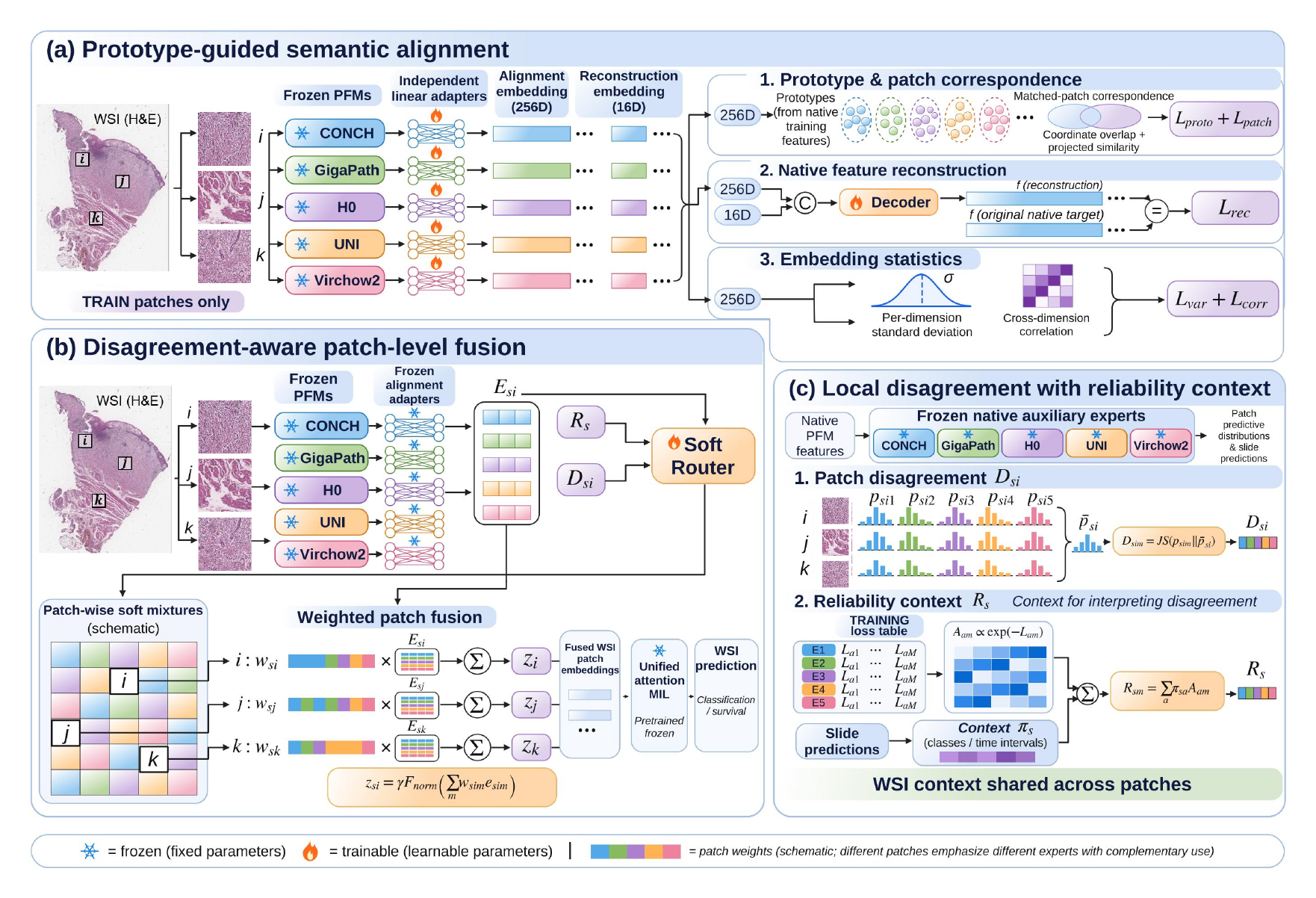}
\caption{\textbf{Overview of \algname{}.}
(a) Prototype-guided alignment learns compatible expert representations through shared-structure alignment, expert-specific reconstruction, and shared-space regularization.
(b) A soft router leverages local predictive disagreement, with WSI-level expert reliability providing global context, to assign patch-specific expert weights at each matched tissue location. The weighted embeddings form a fused patch bag, which is pooled by a frozen pretrained attention MIL predictor.
(c) Frozen native auxiliary experts provide patch-level predictive distributions for JS disagreement and slide-level predictions for WSI-level expert reliability.}
\label{fig:2}
\end{figure*}

Let WSI $s$ contain $N_s$ coordinate-matched patches. At location $i$, each frozen pathology foundation model $m\in\{1,\ldots,M\}$ extracts a native feature $x_{sim}\in\mathbb{R}^{d_m}$. Features from different experts correspond to the same tissue location, with $M=5$ in the full configuration. Classification supervision is a slide label $y_s$; survival supervision consists of an observed time $t_s$ and an event indicator $\delta_s$.

\Cref{fig:2} summarizes \algname{}. Prototype-guided alignment maps coordinate-matched PFM features into a shared space. A soft router uses aligned embeddings, local predictive disagreement, and WSI-level reliability to form an expert mixture at each location. A unified attention MIL predictor aggregates the fused patch embeddings into a slide prediction. \Cref{sec:training} describes its pretraining and subsequent router optimization.

\subsection{Prototype-guided semantic alignment}

Patch-level mixing requires compatible PFM representations while retaining complementary information. Each expert uses an independent linear adapter with a 256-dimensional shared component and a 16-dimensional private component:
\begin{equation}\begin{aligned}
[h_{sim},v_{sim}]&=W_mx_{sim}+b_m,\\
u_{sim}&=h_{sim}/\lVert h_{sim}\rVert_2.
\end{aligned}\label{eq:projection}\end{equation}

\textbf{Shared structure.} Inspired by prototype-based representation learning \cite{swav}, we combine prototype and patch alignment to capture common structure across experts at aggregate and local levels. Native-space prototype banks provide structural references; the retrieved coordinate sets $T_{sk}^{m}$ and $T_{sl}^{n}$ define their overlap $O_{skl}^{mn}=\frac{|T_{sk}^{m}\cap T_{sl}^{n}|}{|T_{sk}^{m}\cup T_{sl}^{n}|}$. This reference is refined using centered, normalized projected prototypes $\widetilde q_{sk}^{m}$, with similarity $S_{skl}^{mn}=\frac{1+\langle\widetilde q_{sk}^{m},\widetilde q_{sl}^{n}\rangle}{2}$:
\begin{equation}
\widetilde C_{skl}^{mn}=\operatorname{softmax}_l\!\left(\frac{\alpha O_{skl}^{mn}+(1-\alpha)S_{skl}^{mn}}{\tau_a}\right).
\label{eq:correspondence}\end{equation}
The correspondence matrix $\mathbf{C}$ follows an exponential moving average of these proposals. Let $q_{sk}^{m}$ denote a retrieved prototype representative after shared projection and normalization, and $a_{sim}$ the native-space soft prototype assignment of a patch. Prototype alignment brings related patterns together, while patch alignment enforces compatibility at the matched locations where fusion occurs:
\begin{equation}\begin{aligned}
\mathcal L_{\mathrm{proto}}&=\operatorname{Avg}_{m<n}\frac{\sum_{s,k,l}C_{skl}^{mn}\lVert q_{sk}^m-q_{sl}^n\rVert_2^2}{\sum_{s,k,l}C_{skl}^{mn}},\\
\rho_{si}^{mn}&=a_{sim}^{\mathsf T}C_s^{mn}a_{sin},\\
\mathcal L_{\mathrm{patch}}&=\operatorname{Avg}_{m<n}\frac{\sum_{s,i}\rho_{si}^{mn}\lVert u_{sim}-u_{sin}\rVert_2^2}{\sum_{s,i}\rho_{si}^{mn}}.
\end{aligned}\label{eq:alignment_terms}\end{equation}
Here, $\rho_{si}^{mn}$ weights alignment compatibility rather than predictive reliability.

\textbf{Expert specificity.} Shared-private decomposition preserves common and domain-specific information \cite{dsn}. We recover native features jointly from $[u_{sim},v_{sim}]$. The private branch accommodates variation that need not align across experts, reducing pressure to discard complementary information. The private branch and decoder are used only during alignment; downstream fusion uses the shared component.

\textbf{Space regularization.} Inspired by VICReg \cite{vicreg}, we regularize the shared space against degenerate solutions. The variance term discourages constant dimensions, while the correlation term suppresses redundant directions. Together, they constrain the shared space to retain informative variation during alignment. The three groups form the complete objective:
\begin{equation}\begin{aligned}
\mathcal L_{\mathrm{align}}={}&\lambda_{\mathrm{proto}}\mathcal L_{\mathrm{proto}}+\lambda_{\mathrm{patch}}\mathcal L_{\mathrm{patch}}\\
&+\lambda_{\mathrm{rec}}\mathcal L_{\mathrm{rec}}+\lambda_{\mathrm{var}}\mathcal L_{\mathrm{var}}+\lambda_{\mathrm{corr}}\mathcal L_{\mathrm{corr}}.
\end{aligned}\label{eq:alignment}\end{equation}

Prototype fitting and alignment use training patches, with checkpoints selected by validation diagnostics. We then freeze the adapters and export $e_{sim}=\operatorname{Normalize}(u_{sim}-\mu_m^{\mathrm{Train}})$, using each expert's global training-anchor mean for all splits.

\subsection{Disagreement-aware patch-level mixture}

At each coordinate-matched location, a soft router combines aligned expert embeddings, local predictive disagreement $D_{si}$, and WSI-level reliability $R_s$ to assign expert contributions. We define the two predictive signals below.

Let $p_{sim}$ denote the predictive distribution of auxiliary expert $m$ at patch $i$ of slide $s$. We compare each expert with the local mean using Jensen--Shannon divergence \cite{js}, forming a task-independent disagreement vector:

\begin{equation}
\overline p_{si}=\tfrac{1}{M}\textstyle\sum_{m=1}^{M}p_{sim},\quad
D_{si}=\left[\operatorname{JS}(p_{sim}\Vert\overline p_{si})\right]_{m=1}^{M}.
\label{eq:disagreement}\end{equation}

Here the brackets collect one JS divergence per expert in a fixed order, so $D_{si}$ is an $M$-dimensional vector that preserves which experts depart from the local mean. For classification, $p_{sim}$ is the class-probability vector from the auxiliary patch readout. For survival, it is an event-time probability vector obtained from the auxiliary conditional hazards \cite{nnet_survival}, including the residual probability of survival beyond the modeled intervals. The same definition therefore describes local predictive differences in both tasks.

We derive a slide-specific expert reliability vector from expert predictive performance across classes or time intervals and the predictions for the current WSI. Let $a$ index a task-specific group, $\ell_{am}(s)$ denote the predictive loss of expert $m$ for slide $s$ in group $a$, and $I_{sa}\in\{0,1\}$ indicate whether the sample is informative for that group (estimation details in Supplementary material). Relative expert reliability and its WSI-level aggregation are defined as:

\begin{equation}\begin{aligned}
L_{am}&=\frac{\sum_s I_{sa}\ell_{am}(s)}{\max(1,\sum_s I_{sa})},\\
A_{am}&=\frac{\exp(-L_{am})}{\sum_{n=1}^{M}\exp(-L_{an})},\\
R_{sm}&=\sum_a\pi_{sa}A_{am},\qquad \sum_a\pi_{sa}=1.
\end{aligned}\label{eq:context}\end{equation}

Here $L_{am}$ measures the mean predictive loss of expert $m$ in group $a$, $A_{am}$ converts it into relative reliability, and $\pi_{sa}$ determines each group's contribution from the predictions for the current WSI.

In classification, $a$ denotes a class, $I_{sa}=1[y_s=a]$, the loss is the negative log-probability of class $a$, and $\pi_{sa}$ is the experts' mean class probability. In survival, $a$ denotes a time interval, $I_{sa}$ indicates whether its conditional hazard outcome is observable under censoring, the loss is the corresponding binary negative log-likelihood, and $\pi_{sa}$ is obtained by averaging the experts' predicted probabilities of being at risk at the interval start and normalizing across intervals. The resulting $R_s$ is shared within a WSI and combines with location-dependent disagreement $D_{si}$ and aligned embeddings to determine patch-level expert proportions.

For each coordinate-matched patch, aligned embeddings $E_{si}=[e_{si1};\ldots;e_{siM}]$, local disagreement $D_{si}$, and WSI-level expert reliability $R_s$ jointly determine the expert proportions at that location:

\begin{equation}\begin{aligned}
w_{si}&=\operatorname{softmax}\!\left(\frac{g_\theta(E_{si},D_{si};R_s)}{\tau_r}\right),\\
z_{si}&=\gamma\mathcal F_{\mathrm{norm}}\!\left(\sum_{m=1}^{M}w_{sim}e_{sim}\right),\\
Z_s&=[z_{s1};\ldots;z_{sN_s}]\in\mathbb R^{N_s\times d}.
\end{aligned}\label{eq:fusion}\end{equation}

Here $w_{sim}$ is expert $m$'s contribution, with $\sum_m w_{sim}=1$. The fused embeddings $z_{si}$ form the WSI bag $Z_s$ supplied to the unified MIL predictor.

\subsection{Training and inference}
\label{sec:training}

We first optimize \Cref{eq:alignment}, then freeze the alignment adapters. To pretrain a unified MIL predictor, we independently draw one expert candidate for every patch:

\begin{equation}\begin{aligned}
k_{si}&\sim\operatorname{Uniform}\{1,\ldots,M\},\quad z_{si}^{\mathrm{pre}}=\gamma e_{si,k_{si}},\\
\phi^*&=\arg\min_\phi\mathbb E_k\!\left[\mathcal L_{\mathrm{task}}\!\left(\operatorname{MIL}_\phi(\{z_{si}^{\mathrm{pre}}\}),\mathcal Y_s\right)\right].
\end{aligned}\label{eq:pretraining}\end{equation}
Here $\mathcal Y_s$ denotes the task supervision.

Different locations in the same slide can therefore use different experts during pretraining. Classification uses a class-prior-adjusted cross-entropy objective; survival uses a censoring-aware discrete-time negative log-likelihood. We choose the MIL checkpoint on validation performance and freeze it before router training.

After pretraining, we freeze the alignment adapters and the unified MIL predictor and optimize the disagreement-aware fusion module. The objective combines a task loss with a load-balancing regularizer, a common mechanism in expert routing \cite{sparse_moe,switch}. Let $\overline w_m$ denote the mean weight of expert $m$ over all valid patches in a minibatch:

\begin{equation}
\mathcal L_{\mathrm{router}}=\mathcal L_{\mathrm{task}}+\lambda_{\mathrm{bal}}\!\left(M\sum_m\overline w_m^2-1\right).
\label{eq:router_objective}\end{equation}

Only the fusion parameters $\theta$ are updated. Task gradients pass through the fixed MIL predictor to the fusion module, adapting patch-level expert mixtures to the prediction task. The load-balancing term regulates overall expert usage while allowing different patches to adopt different mixture proportions. 

At inference, frozen adapters and auxiliary predictors provide the inputs to \Cref{eq:fusion}. The unified MIL predicts $\widehat y_s=\operatorname{MIL}_{\phi}(Z_s)$, producing class probabilities for classification or conditional hazards and the corresponding survival curve for survival prediction.


\section{Experiments}

\subsection{Experimental setup}

\noindent\textbf{Datasets and tasks.} We evaluate ten TCGA classification tasks \cite{tcga}, reporting eight in \Cref{tab:1}: CESC, COAD\_READ, SKCM, LUAD KRAS status, LUAD expression subtype, BRCA histology, BRCA PR status, and BRCA HER2 status. EBRAINS evaluates 30-class brain tumour classification \cite{ebrains}, using five training seeds on the fixed 573-slide, 539-patient benchmark test split \cite{conch}. Survival prediction experiments cover CRC, PAAD, BLCA, LUSC, COAD, and UCEC.

\noindent\textbf{Baselines.} We compare with five classification baselines and three survival baselines. Single PFM uses the single-feature model with the best validation performance. Ensemble combines five independently trained single-feature models: for classification, it takes the arithmetic mean of their logits and converts the result into class probabilities; for survival prediction, it uses the task-specific aggregation protocols detailed in the supplementary material. Simple MoE projects the five native feature streams to a common dimension, selects experts through patch-level routing, and uses attention MIL for prediction, without the proposed semantic alignment or disagreement-aware mechanism. TCGA classification uses five-fold evaluation covering all samples; EBRAINS uses its official test split; survival results are reported on 30\% subsets of test patients. Classification additionally includes self-implemented AdaFusion \cite{adafusion} and LogitProd \cite{logitprod}. Classification is evaluated using balanced accuracy (BACC) \cite{balanced_accuracy}, and survival prediction using the concordance index (C-index) \cite{harrell}, with higher values indicating better performance. Kaplan--Meier curves \cite{kaplan_meier} illustrate high/low-risk survival differences, assessed using the log-rank test \cite{mantel}.

\noindent\textbf{Implementation details.} We use frozen features from CONCH v1.5, GigaPath, H-optimus-0, UNI, and Virchow2, and map them to a 256-dimensional representation space using alignment adapters. We use AdamW \cite{adamw} with default initial learning rates of $5\times10^{-4}$, $10^{-3}$, and $3\times10^{-4}$ for alignment, MIL pretraining, and router training, respectively, and weight decay of $10^{-4}$. Task-specific settings and complete hyperparameters are provided in the supplementary material.

\begin{table*}[!tp]
\centering
\caption{\textbf{Classification BACC (\%), mean $\pm$ SD.} TCGA: five folds; EBRAINS: five training seeds. Bold: highest mean. AdaFusion is self-implemented. Checkpoints and Single PFM are validation-selected; configuration and task selection details are in the supplementary material.}
\label{tab:1}
\small
\setlength{\tabcolsep}{1.5pt}
\renewcommand{\arraystretch}{1.14}
\begin{tabular*}{\linewidth}{@{\extracolsep{\fill}}l*{6}{c}@{}}
\toprule
Dataset & \shortstack{Single\\PFM} & Ensemble & \shortstack{Simple\\MoE} & AdaFusion & LogitProd & \algname{}  \\
\midrule
CESC & 90.91\,\ensuremath{\pm}\,6.37 & 93.25\,\ensuremath{\pm}\,3.47 & 83.76\,\ensuremath{\pm}\,10.46 & 89.67\,\ensuremath{\pm}\,6.34 & 93.70\,\ensuremath{\pm}\,4.04 & \textbf{95.02\,\ensuremath{\pm}\,3.55} \\
COAD\_READ & \textbf{88.62\,\ensuremath{\pm}\,9.00} & 85.58\,\ensuremath{\pm}\,13.96 & 83.28\,\ensuremath{\pm}\,10.66 & 78.40\,\ensuremath{\pm}\,10.03 & 85.58\,\ensuremath{\pm}\,13.96 & 86.35\,\ensuremath{\pm}\,13.90 \\
LUAD KRAS & 59.45\,\ensuremath{\pm}\,9.67 & 57.37\,\ensuremath{\pm}\,4.21 & 60.05\,\ensuremath{\pm}\,6.27 & 60.01\,\ensuremath{\pm}\,3.76 & 57.97\,\ensuremath{\pm}\,5.45 & \textbf{61.02\,\ensuremath{\pm}\,9.12} \\
LUAD expression subtype & 69.88\,\ensuremath{\pm}\,5.43 & 70.12\,\ensuremath{\pm}\,6.99 & 67.57\,\ensuremath{\pm}\,6.96 & 65.29\,\ensuremath{\pm}\,4.32 & 70.47\,\ensuremath{\pm}\,7.55 & \textbf{72.36\,\ensuremath{\pm}\,3.68} \\
SKCM & 79.23\,\ensuremath{\pm}\,3.59 & 82.67\,\ensuremath{\pm}\,3.15 & 79.74\,\ensuremath{\pm}\,6.01 & 75.17\,\ensuremath{\pm}\,5.42 & 82.67\,\ensuremath{\pm}\,3.15 & \textbf{83.05\,\ensuremath{\pm}\,6.12} \\
BRCA Histology & 89.21\,\ensuremath{\pm}\,4.06 & 91.43\,\ensuremath{\pm}\,2.14 & 88.58\,\ensuremath{\pm}\,3.79 & 88.98\,\ensuremath{\pm}\,1.89 & 91.17\,\ensuremath{\pm}\,3.15 & \textbf{92.04\,\ensuremath{\pm}\,2.40} \\
BRCA PR & 72.13\,\ensuremath{\pm}\,2.68 & 73.97\,\ensuremath{\pm}\,0.97 & 72.15\,\ensuremath{\pm}\,2.11 & 73.14\,\ensuremath{\pm}\,3.17 & 74.25\,\ensuremath{\pm}\,0.91 & \textbf{74.43\,\ensuremath{\pm}\,1.86} \\
BRCA HER2 & 63.04\,\ensuremath{\pm}\,5.51 & 63.54\,\ensuremath{\pm}\,5.42 & 63.00\,\ensuremath{\pm}\,4.77 & 58.44\,\ensuremath{\pm}\,3.97 & 63.21\,\ensuremath{\pm}\,6.14 & \textbf{65.53\,\ensuremath{\pm}\,4.11} \\
\midrule
EBRAINS (official) & 70.05\,\ensuremath{\pm}\,0.63 & 73.26\,\ensuremath{\pm}\,0.96 & 63.48\,\ensuremath{\pm}\,3.15 & 67.06\,\ensuremath{\pm}\,1.43 & 73.28\,\ensuremath{\pm}\,0.88 & \textbf{74.53\,\ensuremath{\pm}\,1.25} \\
\bottomrule
\end{tabular*}
\end{table*}

\begin{table*}[!t]
\centering
\begin{minipage}{\textwidth}
\centering
\caption{\textbf{Survival C-index.} All four methods use identical patients. Bold: highest mean. Selection protocols and complete-cohort results are in the supplementary material.}
\label{tab:2}
\small
\setlength{\tabcolsep}{0.5pt}
\renewcommand{\arraystretch}{1.08}
\begin{tabular*}{\linewidth}{@{\extracolsep{\fill}}lcccc@{}}
\toprule
Dataset & \shortstack{Single\\PFM} & Ensemble & \shortstack{Simple\\MoE} & \algname{} \\
\midrule
CRC & 0.5778\,\ensuremath{\pm}\,0.1335 & 0.6805\,\ensuremath{\pm}\,0.1106 & 0.6432\,\ensuremath{\pm}\,0.0613 & \textbf{0.7036\,\ensuremath{\pm}\,0.1084} \\
PAAD & 0.5662\,\ensuremath{\pm}\,0.1886 & 0.6263\,\ensuremath{\pm}\,0.1495 & 0.5216\,\ensuremath{\pm}\,0.2426 & \textbf{0.6494\,\ensuremath{\pm}\,0.1839} \\
BLCA & 0.6401\,\ensuremath{\pm}\,0.1166 & 0.6598\,\ensuremath{\pm}\,0.1038 & 0.6448\,\ensuremath{\pm}\,0.1594 & \textbf{0.6780\,\ensuremath{\pm}\,0.1418} \\
LUSC & 0.5087\,\ensuremath{\pm}\,0.0747 & 0.5608\,\ensuremath{\pm}\,0.1133 & 0.5624\,\ensuremath{\pm}\,0.0317 & \textbf{0.5872\,\ensuremath{\pm}\,0.0533} \\
COAD & 0.6724\,\ensuremath{\pm}\,0.0653 & 0.6774\,\ensuremath{\pm}\,0.0381 & 0.6234\,\ensuremath{\pm}\,0.0840 & \textbf{0.6952\,\ensuremath{\pm}\,0.0462} \\
UCEC & 0.5850\,\ensuremath{\pm}\,0.1025 & 0.6367\,\ensuremath{\pm}\,0.1138 & 0.5906\,\ensuremath{\pm}\,0.1390 & \textbf{0.6505\,\ensuremath{\pm}\,0.0830} \\
\bottomrule
\end{tabular*}
\end{minipage}

\par\vspace{8pt}
\begin{minipage}{\textwidth}
\centering
\caption{\textbf{Component ablations.} Complete-test-cohort mean $\pm$ SD. Dim. only: dimension-only alignment; Aligned: semantic alignment. Hard: Top-1; otherwise soft routing. \algname{}: Aligned + Soft + R + D. Aligned variants share a frozen MIL within each fold. All-task results and control protocols are in the supplementary material.}
\label{tab:3}
\small
\setlength{\tabcolsep}{1pt}
\renewcommand{\arraystretch}{1.12}
\begin{tabular*}{\linewidth}{@{\extracolsep{\fill}}p{.36\linewidth}ccc@{}}
\toprule
Configuration & \shortstack{SKCM\\BACC (\%)} & \shortstack{CESC\\BACC (\%)} & \shortstack{BLCA\\C-index} \\
\midrule
Dim. only + Soft & 78.73\,\ensuremath{\pm}\,6.18 & 88.39\,\ensuremath{\pm}\,4.36 & 0.5637\,\ensuremath{\pm}\,0.0655 \\
Dim. only + R + D & 82.03\,\ensuremath{\pm}\,3.08 & 90.17\,\ensuremath{\pm}\,3.52 & 0.5615\,\ensuremath{\pm}\,0.0627 \\
Aligned + Hard & 80.45\,\ensuremath{\pm}\,2.97 & 89.41\,\ensuremath{\pm}\,4.31 & 0.5940\,\ensuremath{\pm}\,0.0460 \\
Aligned + Soft & 82.28\,\ensuremath{\pm}\,5.26 & 94.36\,\ensuremath{\pm}\,2.61 & 0.6057\,\ensuremath{\pm}\,0.0582 \\
Aligned + Soft + R & 82.71\,\ensuremath{\pm}\,6.04 & 93.90\,\ensuremath{\pm}\,3.16 & 0.6030\,\ensuremath{\pm}\,0.0591 \\
Aligned + Soft + D & 82.53\,\ensuremath{\pm}\,5.39 & 93.69\,\ensuremath{\pm}\,2.96 & 0.6021\,\ensuremath{\pm}\,0.0602 \\
\textbf{\algname{}} & \textbf{83.05\,\ensuremath{\pm}\,6.12} & \textbf{95.02\,\ensuremath{\pm}\,3.55} & \textbf{0.6780\,\ensuremath{\pm}\,0.1418} \\
\bottomrule
\end{tabular*}
\end{minipage}

\end{table*}
\subsection{Main results}

\noindent\textbf{Classification.} Across six methods, \algname{} achieves the highest mean BACC on eight of the nine tasks in \Cref{tab:1}, and exceeds Ensemble, Simple MoE, AdaFusion, and LogitProd on every displayed task. On EBRAINS, BACC increases from 73.26\% for Ensemble to 74.53\% for \algname{}, a gain of 1.27 percentage points.

\begin{figure}[!tbp]
\centering
\includegraphics[width=0.98088688\linewidth]{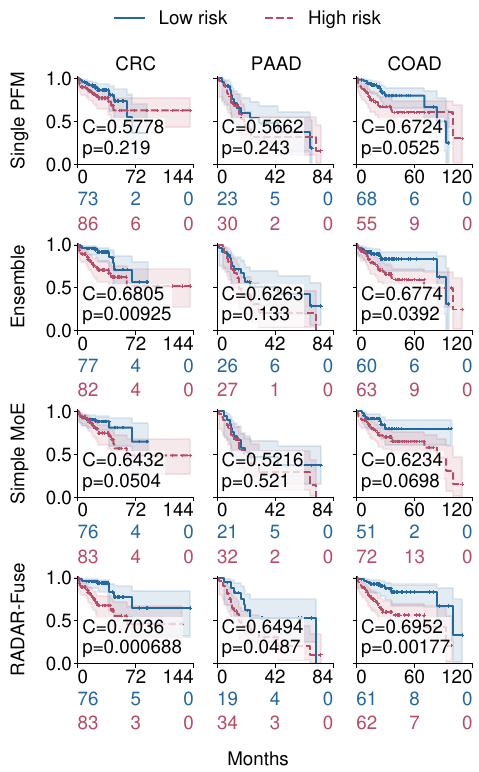}
\caption{\textbf{Survival risk stratification.} Columns: CRC (159 patients), PAAD (53), COAD (123); rows: Single PFM, Ensemble, Simple MoE, \algname{}. Solid blue/dashed red: low/high risk, using fixed within-fold validation medians. Shading: 95\% KM intervals; plus signs: censoring; colored counts: at risk. C: mean within-fold C-index; p: raw fold-stratified log-rank. COAD overlaps CRC.}
\label{fig:3}
\label{fig:3-lower}
\end{figure}

\noindent\textbf{Survival prediction.} \Cref{tab:2} compares risk-ranking performance across the six survival tasks. \algname{} achieves higher C-index than Single PFM, Ensemble, and Simple MoE on the displayed patient subsets, showing that the fusion framework can also support time-to-event prediction. \Cref{fig:3} presents KM curves for CRC, PAAD, and COAD using Single PFM, Ensemble, Simple MoE, and \algname{}. Subset-selection details, baseline protocols, and complete-cohort results are provided in the supplementary material.

\begin{figure}[!tbp]
\centering
\includegraphics[width=0.98290598\linewidth]{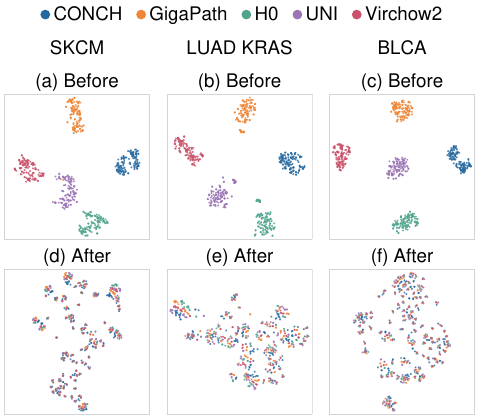}
\caption{\textbf{Cross-model alignment on SKCM, LUAD KRAS, and BLCA.} Top (a--c): dimension-only projection; bottom (d--f): PrototypeBank alignment. Colors denote five PFMs at 128 matched held-out patches per task. Each panel uses an independent t-SNE fit; color mixing qualitatively illustrates reduced cross-model separation.}
\label{fig:4}
\end{figure}

\subsection{Component analysis}

\noindent\textbf{Aligned representation space.} \Cref{fig:4} uses t-SNE \cite{tsne} to visualize representations from five PFMs before and after semantic alignment on SKCM, LUAD KRAS, and BLCA. Before alignment, embeddings of the same tissue locations predominantly form separate clusters according to PFM identity; after alignment, embeddings from different PFMs intermingle within common local structures. This change provides qualitative evidence that prototype-guided alignment reduces cross-expert representation separation, establishing a basis for fusing expert features at the same patch location.

\noindent\textbf{Effect of alignment and disagreement-aware routing.} \Cref{tab:3} compares alignment and routing configurations. Semantic alignment improves ordinary Soft Router over dimension-only projection (rows~1 and~4), including a 5.97-point BACC gain on CESC and a 0.0419 C-index gain on BLCA. Soft Router also outperforms Hard Top-1 on all three tasks (rows~3 and~4). \algname{} (joint R+D) achieves the highest means, exceeding ordinary soft routing and either single-signal variant (rows~4--7). With both signals present, semantic alignment remains better than dimension-only projection (rows~2 and~7). Detailed control settings are provided in the supplementary material.

\begin{table}[!t]
\centering
\caption{Selected PFM subsets on LUAD KRAS. BACC (\%), mean $\pm$ SD. Seven configurations with gains over both comparators are shown; all sixteen appear in the supplement. C/G/H/U/V denote CONCH/GigaPath/H0/UNI/Virchow2.}
\label{tab:4}
\small
\setlength{\tabcolsep}{1.5pt}
\renewcommand{\arraystretch}{1.10}
\begin{tabular*}{\columnwidth}{@{\extracolsep{\fill}}lccc@{}}
\toprule
PFMs & Ensemble & Uniform & \algname{} \\
\midrule
C+G+V & 58.97\,\ensuremath{\pm}\,0.98 & 62.03\,\ensuremath{\pm}\,8.65 & \textbf{62.86\,\ensuremath{\pm}\,7.83} \\
G+H+U & 57.45\,\ensuremath{\pm}\,8.36 & 60.80\,\ensuremath{\pm}\,8.43 & \textbf{62.24\,\ensuremath{\pm}\,8.15} \\
G+H+V & 54.50\,\ensuremath{\pm}\,5.35 & 59.79\,\ensuremath{\pm}\,5.27 & \textbf{60.58\,\ensuremath{\pm}\,8.61} \\
C+G+H+U & 60.05\,\ensuremath{\pm}\,6.29 & 58.14\,\ensuremath{\pm}\,9.62 & \textbf{62.12\,\ensuremath{\pm}\,9.12} \\
C+G+H+V & 59.19\,\ensuremath{\pm}\,1.57 & 60.36\,\ensuremath{\pm}\,8.22 & \textbf{61.84\,\ensuremath{\pm}\,9.19} \\
C+H+U+V & 57.58\,\ensuremath{\pm}\,2.98 & 60.90\,\ensuremath{\pm}\,8.28 & \textbf{61.99\,\ensuremath{\pm}\,8.16} \\
C+G+H+U+V & 57.37\,\ensuremath{\pm}\,4.21 & 59.28\,\ensuremath{\pm}\,8.78 & \textbf{61.02\,\ensuremath{\pm}\,9.12} \\
\bottomrule
\end{tabular*}
\end{table}

\begin{figure*}[!tbp]
\centering
\includegraphics[width=0.98812219\linewidth]{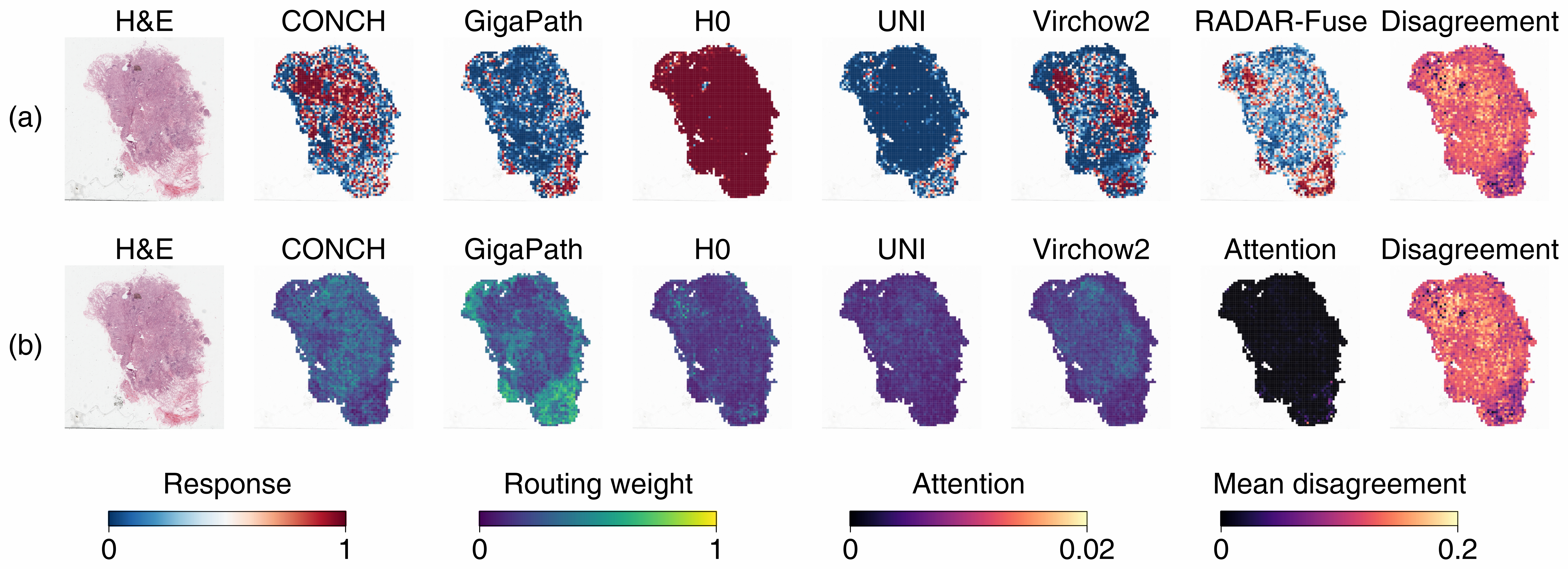}
\caption{\textbf{Spatial expert responses and routing for TCGA-53-7626 (LUAD KRAS).} The maps cover 2687 matched tissue locations; the reference class is KRAS none. (a) H\&E, five auxiliary reference-class responses, the \algname{} response, and Disagreement. (b) H\&E, five expert routing weights, MIL attention, and Disagreement. Disagreement is the mean JS divergence across five experts. The four color bars give the response, routing-weight, attention, and mean-disagreement scales. Maps use frozen model weights over all available matched locations, without interpolation.}
\label{fig:5}
\end{figure*}

\subsection{Robustness to PFM composition}

\noindent\textbf{Effect of PFM composition.} \Cref{tab:4} evaluates three- to five-PFM subsets on LUAD KRAS against output-level Ensemble and uniform averaging of aligned features. \algname{} achieves higher BACC in the displayed configurations. All sixteen combinations are reported in the supplementary material.

\subsection{Spatial analysis of disagreement-aware routing}


Spatial analysis demonstrates that \algname{} enables location-dependent expert fusion, distinct from MIL-based cross-patch aggregation. We illustrate this using a representative LUAD KRAS case, TCGA-53-7626 (\Cref{fig:5}). Different PFMs exhibit distinct spatial prediction patterns, with H0 assigning high reference-class probabilities across much of the tissue. The disagreement map D captures these differences and guides patch-specific routing. Expert weights vary across locations, whereas MIL attention focuses on fewer patches, demonstrating the complementary roles of local expert fusion and slide-level evidence aggregation.

\subsection{Expert usage}
\begin{figure}[!tbp]
\centering
\includegraphics[width=0.94538884\linewidth]{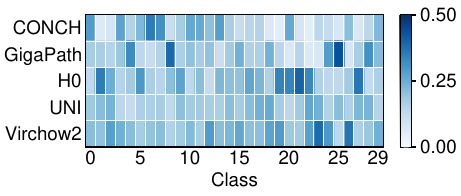}
\caption{\textbf{Class-wise expert usage on EBRAINS.} Rows denote five PFMs and columns tumor-classes 0--29. Weights are averaged over patches within each WSI, then equally over WSIs of the same class. Colors show original weights on a fixed 0--0.5 scale.}
\label{fig:7}
\end{figure}
\Cref{fig:7} summarizes class-wise expert usage on the EBRAINS official test set for seed 101. The expert receiving the largest class-mean weight varies across classes. These statistics describe class-dependent expert allocation and complement the patch-level spatial examples in \Cref{fig:5}.


\section{Discussion and limitations}

Coordinate-matched tissue provides a shared reference for heterogeneous encoders. Prototype- and patch-level constraints connect tissue patterns and individual locations, enabling fusion without assuming corresponding native feature axes. Gains over dimension-only projection in \Cref{tab:3} and distributional changes in \Cref{fig:4} support this design.

R and D combine WSI-level reliability context with local response differences. Their joint configuration achieves the highest means on all three tasks in \Cref{tab:3}, supporting their complementary use for routing.

Soft fusion retains multiple experts at each location before MIL aggregation. Its advantage over Hard Top-1 in \Cref{tab:3} supports retaining complementary contributions, while \Cref{fig:5} illustrates location-dependent weights. Routing combines experts within a patch; MIL aggregates fused embeddings across patches.

\noindent\textbf{Limitations.} Regional reliability estimates could capture finer tissue variation. Prospective multicenter evaluation could assess robustness across staining protocols, scanners, and patient populations.


\section{Conclusion}


We presented \algfullname{} (\algname{}), a disagreement-aware framework for adaptive fusion of heterogeneous PFMs. Through prototype-guided semantic alignment, \algname{} establishes a shared representation space and leverages local predictive disagreement and expert reliability to guide patch-level fusion before MIL aggregation. Experiments across classification and survival tasks demonstrate its advantages over conventional ensembling and alternative fusion strategies.
Beyond image-only pathology foundation models fusion, this paradigm offers potential for multimodal pathology--omics integration by aligning and adaptively combining histological and molecular representations. More broadly, this paradigm offers a general strategy for adaptive collaboration among heterogeneous experts. Its modular design also facilitates integration into existing computational pathology workflows, paving the way for scalable clinical applications and more precise patient care.


\clearpage
\section*{LLM Usage Statement}
We used OpenAI ChatGPT and Codex to assist with manuscript drafting and editing, and code development and debugging. OpenAI image-generation tools were used to create illustrative assets for conceptual figures. The authors take full responsibility for the scientific claims, experimental results, citations, and final content.

{
    \small
    \raggedbottom
    \bibliographystyle{ieeenat_fullname}
    \bibliography{main}

@inproceedings{abmil,
  title = {Attention-based Deep Multiple Instance Learning},
  author = {Ilse, Maximilian and Tomczak, Jakub and Welling, Max},
  booktitle = {Proceedings of the 35th International Conference on Machine Learning},
  volume = {80},
  pages = {2127--2136},
  year = {2018},
  url = {https://proceedings.mlr.press/v80/ilse18a.html},
}

@inproceedings{sparse_moe,
  title = {Outrageously Large Neural Networks: The Sparsely-Gated Mixture-of-Experts Layer},
  author = {Shazeer, Noam and Mirhoseini, Azalia and Maziarz, Krzysztof and Davis, Andy and Le, Quoc and Hinton, Geoffrey and Dean, Jeff},
  booktitle = {International Conference on Learning Representations},
  year = {2017},
  url = {https://arxiv.org/abs/1701.06538},
}

@inproceedings{deep_ensembles,
  title = {Simple and Scalable Predictive Uncertainty Estimation using Deep Ensembles},
  author = {Lakshminarayanan, Balaji and Pritzel, Alexander and Blundell, Charles},
  booktitle = {Advances in Neural Information Processing Systems},
  volume = {30},
  year = {2017},
  url = {https://proceedings.neurips.cc/paper/2017/hash/9ef2ed4b7fd2c810847ffa5fa85bce38-Abstract.html},
}

@inproceedings{swav,
  title = {Unsupervised Learning of Visual Features by Contrasting Cluster Assignments},
  author = {Caron, Mathilde and Misra, Ishan and Mairal, Julien and Goyal, Priya and Bojanowski, Piotr and Joulin, Armand},
  booktitle = {Advances in Neural Information Processing Systems},
  volume = {33},
  year = {2020},
  url = {https://proceedings.neurips.cc/paper/2020/hash/70feb62b69f16e0238f741fab228fec2-Abstract.html},
}

@inproceedings{vicreg,
  title = {{VICReg}: Variance-Invariance-Covariance Regularization for Self-Supervised Learning},
  author = {Bardes, Adrien and Ponce, Jean and LeCun, Yann},
  booktitle = {International Conference on Learning Representations},
  year = {2022},
  url = {https://openreview.net/forum?id=iWpcWZ8phD},
}

@misc{virchow2,
  howpublished = {arXiv:2408.00738},
  title = {{Virchow2}: Scaling Self-Supervised Mixed Magnification Models in Pathology},
  url = {https://arxiv.org/abs/2408.00738},
  author = {Zimmermann, Eric and Vorontsov, Eugene and Viret, Julian and Casson, Adam and Zelechowski, Michal and Shaikovski, George and Tenenholtz, Neil and Hall, James and Klimstra, David and Yousfi, Razik and Fuchs, Thomas and Fusi, Nicolo and Liu, Siqi and Severson, Kristen},
  year = {2024},
}

@inproceedings{deep_mutual_learning,
  title = {Deep Mutual Learning},
  author = {Zhang, Ying and Xiang, Tao and Hospedales, Timothy M. and Lu, Huchuan},
  booktitle = {Proceedings of the IEEE Conference on Computer Vision and Pattern Recognition},
  pages = {4320--4328},
  year = {2018},
  url = {https://openaccess.thecvf.com/content_cvpr_2018/html/Zhang_Deep_Mutual_Learning_CVPR_2018_paper.html},
}

@article{conch,
  journal = {Nature Medicine},
  year = {2024},
  title = {A visual-language foundation model for computational pathology},
  url = {https://www.nature.com/articles/s41591-024-02856-4},
  author = {Lu, Ming Y. and Chen, Bowen and Williamson, Drew F. K. and Chen, Richard J. and Liang, Ivy and Ding, Tong and Jaume, Guillaume and Odintsov, Igor and Le, Long Phi and Gerber, Georg and Parwani, Anil V. and Zhang, Andrew and Mahmood, Faisal},
  volume = {30},
  number = {3},
  pages = {863--874},
  doi = {10.1038/s41591-024-02856-4},
}

@article{uni,
  journal = {Nature Medicine},
  year = {2024},
  title = {Towards a general-purpose foundation model for computational pathology},
  url = {https://www.nature.com/articles/s41591-024-02857-3},
  author = {Chen, Richard J. and Ding, Tong and Lu, Ming Y. and Williamson, Drew F. K. and Jaume, Guillaume and Song, Andrew H. and Chen, Bowen and Zhang, Andrew and Shao, Daniel and Shaban, Muhammad and Williams, Mane and Oldenburg, Lukas and Weishaupt, Luca L. and Wang, Judy J. and Vaidya, Anurag and Le, Long Phi and Gerber, Georg and Sahai, Sharifa and Williams, Walt and Mahmood, Faisal},
  volume = {30},
  number = {3},
  pages = {850--862},
  doi = {10.1038/s41591-024-02857-3},
}

@article{gigapath,
  journal = {Nature},
  year = {2024},
  title = {A whole-slide foundation model for digital pathology from real-world data},
  url = {https://www.nature.com/articles/s41586-024-07441-w},
  author = {Xu, Hanwen and Usuyama, Naoto and Bagga, Jaspreet and Zhang, Sheng and Rao, Rajesh and Naumann, Tristan and Wong, Cliff and Gero, Zelalem and Gonz{\'a}lez, Javier and Gu, Yu and Xu, Yanbo and Wei, Mu and Wang, Wenhui and Ma, Shuming and Wei, Furu and Yang, Jianwei and Li, Chunyuan and Gao, Jianfeng and Rosemon, Jaylen and Bower, Tucker and Lee, Soohee and Weerasinghe, Roshanthi and Wright, Bill J. and Robicsek, Ari and Piening, Brian and Bifulco, Carlo and Wang, Sheng and Poon, Hoifung},
  volume = {630},
  number = {8015},
  pages = {181--188},
  doi = {10.1038/s41586-024-07441-w},
}

@misc{h0,
  author = {{Bioptimus}},
  year = {2024},
  howpublished = {\url{https://huggingface.co/bioptimus/H-optimus-0}},
  title = {{H-optimus-0}: Official model card},
  url = {https://huggingface.co/bioptimus/H-optimus-0},
  note = {Model released July 2024; accessed November 16, 2026},
}

@misc{fusecpath,
  title = {Fusion of Multi-scale Heterogeneous Pathology Foundation Models for Whole Slide Image Analysis},
  author = {Zhidong Yang and Xiuhui Shi and Wei Ba and Zhigang Song and Haijing Luan and Taiyuan Hu and Senlin Lin and Jiguang Wang and Shaohua Kevin Zhou and Rui Yan},
  year = {2025},
  eprint = {2510.27237},
  archiveprefix = {arXiv},
  primaryclass = {cs.CV},
  url = {https://arxiv.org/abs/2510.27237},
  howpublished = {arXiv:2510.27237},
}

@misc{ffmcp,
  title = {{FFM-CP}: Cross-Backbone Fusion of Vision-Language Foundation Models for Few-Shot Computational Pathology},
  author = {Anh-Tien Nguyen and Trung Dang and Nghiem Tuong Diep and Bui Ngoc Han Nguyen and Tan-Ha Mai and Miriam Cindy Maurer and Phuong Hoa Nguyen and Thi Thuy Uyen Nguyen and Youngjun Park and Daniel Sonntag and Duy Minh Ho Nguyen and Anne-Christin Hauschild},
  year = {2026},
  eprint = {2609.27710},
  archiveprefix = {arXiv},
  primaryclass = {cs.CV},
  url = {https://arxiv.org/abs/2609.27710},
  howpublished = {arXiv:2609.27710},
}

@misc{adafusion,
  title = {Understanding Synergistic Interactions among Pathology Foundation Models via Adaptive Fusion},
  author = {Yuxiang Xiao and Yang Hu and Bin Li and Tianyang Zhang and Zexi Li and Huazhu Fu and Jens Rittscher and Kaixiang Yang},
  year = {2026},
  eprint = {2608.01370},
  archiveprefix = {arXiv},
  primaryclass = {cs.CV},
  url = {https://arxiv.org/abs/2608.01370},
  howpublished = {arXiv:2608.01370},
}

@article{elf,
  title = {Ensemble learning of pathology foundation models for precision oncology},
  author = {Xiangde Luo and Xiyue Wang and Feyisope Eweje and Xiaoming Zhang and Juan Luis Gomez Marti and Sarah Cascarino and Sen Yang and Yuchen Li and Ryan Quinton and Jinxi Xiang and Yuanfeng Ji and Zhe Li and Yijiang Chen and Colin Bergstrom and Ted Kim and Francesca Maria Olguin and Kelley Yuan and Matthew Abikenari and Andrew Heider and Sierra Willens and Sanjeeth Rajaram and Robert West and Joel Neal and Adam Schoenfeld and Maximilian Diehn and Chad Vanderbilt and Ruijiang Li},
  journal = {Cancer Cell},
  volume = {44},
  pages = {1981--1996.e8},
  year = {2026},
  doi = {10.1016/j.ccell.2026.08.008},
  url = {https://doi.org/10.1016/j.ccell.2026.08.008},
  number = {10},
}

@article{fm2,
  title = {{FM2}: Fusing multiple foundation models for pathology image analysis via disentangled consensus-divergence representation},
  author = {Yu, Ziqi and Zhang, Shengjie and Qiao, Nidan and Zhao, Yao and Yu, Lequan and Peng, Tingying and Zhang, Xiao-Yong},
  journal = {Information Fusion},
  volume = {127},
  pages = {103840},
  year = {2026},
  doi = {10.1016/j.inffus.2025.103840},
  url = {https://doi.org/10.1016/j.inffus.2025.103840},
}

@article{clam,
  title = {Data-efficient and weakly supervised computational pathology on whole-slide images},
  author = {Lu, Ming Y. and Williamson, Drew F. K. and Chen, Tiffany Y. and Chen, Richard J. and Barbieri, Matteo and Mahmood, Faisal},
  year = {2021},
  journal = {Nature Biomedical Engineering},
  url = {https://doi.org/10.1038/s41551-020-00682-w},
  doi = {10.1038/s41551-020-00682-w},
  volume = {5},
  pages = {555--570},
}

@article{titan,
  title = {A multimodal whole-slide foundation model for pathology},
  author = {Ding, Tong and Wagner, Sophia J. and Song, Andrew H. and Chen, Richard J. and Lu, Ming Y. and Zhang, Andrew and Vaidya, Anurag J. and Jaume, Guillaume and Shaban, Muhammad and Kim, Ahrong and Williamson, Drew F. K. and Robertson, Harry and Chen, Bowen and Almagro-Pérez, Cristina and Doucet, Paul and Sahai, Sharifa and Chen, Chengkuan and Chen, Christina S. and Komura, Daisuke and Kawabe, Akihiro and Ochi, Mieko and Sato, Shinya and Yokose, Tomoyuki and Miyagi, Yohei and Ishikawa, Shumpei and Gerber, Georg and Peng, Tingying and Le, Long Phi and Mahmood, Faisal},
  year = {2025},
  journal = {Nature Medicine},
  url = {https://doi.org/10.1038/s41591-025-03982-3},
  doi = {10.1038/s41591-025-03982-3},
  volume = {31},
  pages = {3749--3761},
}

@article{tcga,
  title = {The Cancer Genome Atlas {Pan-Cancer} analysis project},
  author = {{The Cancer Genome Atlas Research Network} and Weinstein, John N and Collisson, Eric A and Mills, Gordon B and Shaw, Kenna R Mills and Ozenberger, Brad A and Ellrott, Kyle and Shmulevich, Ilya and Sander, Chris and Stuart, Joshua M},
  year = {2013},
  journal = {Nature Genetics},
  url = {https://doi.org/10.1038/ng.2764},
  doi = {10.1038/ng.2764},
  volume = {45},
  pages = {1113--1120},
}

@article{jacobs_moe,
  title = {Adaptive Mixtures of Local Experts},
  author = {Jacobs, Robert A. and Jordan, Michael I. and Nowlan, Steven J. and Hinton, Geoffrey E.},
  year = {1991},
  journal = {Neural Computation},
  url = {https://doi.org/10.1162/neco.1991.3.1.79},
  doi = {10.1162/neco.1991.3.1.79},
  volume = {3},
  pages = {79--87},
}

@inproceedings{dsmil,
  title = {Dual-Stream Multiple Instance Learning Network for Whole Slide Image Classification With Self-Supervised Contrastive Learning},
  author = {Li, Bin and Li, Yin and Eliceiri, Kevin W.},
  year = {2021},
  booktitle = {Proceedings of the IEEE/CVF Conference on Computer Vision and Pattern Recognition},
  url = {https://openaccess.thecvf.com/content/CVPR2021/html/Li_Dual-Stream_Multiple_Instance_Learning_Network_for_Whole_Slide_Image_Classification_CVPR_2021_paper.html},
  pages = {14318--14328},
}

@inproceedings{transmil,
  title = {{TransMIL}: Transformer based Correlated Multiple Instance Learning for Whole Slide Image Classification},
  author = {Shao, Zhuchen and Bian, Hao and Chen, Yang and Wang, Yifeng and Zhang, Jian and Ji, Xiangyang and Zhang, Yongbing},
  year = {2021},
  booktitle = {Advances in Neural Information Processing Systems},
  url = {https://proceedings.neurips.cc/paper/2021/hash/10c272d06794d3e5785d5e7c5356e9ff-Abstract.html},
  volume = {34},
  pages = {2136--2147},
}

@inproceedings{dtfd,
  title = {{DTFD-MIL}: Double-Tier Feature Distillation Multiple Instance Learning for Histopathology Whole Slide Image Classification},
  author = {Zhang, Hongrun and Meng, Yanda and Zhao, Yitian and Qiao, Yihong and Yang, Xiaoyun and Coupland, Sarah E. and Zheng, Yalin},
  year = {2022},
  booktitle = {Proceedings of the IEEE/CVF Conference on Computer Vision and Pattern Recognition},
  url = {https://openaccess.thecvf.com/content/CVPR2022/html/Zhang_DTFD-MIL_Double-Tier_Feature_Distillation_Multiple_Instance_Learning_for_Histopathology_Whole_CVPR_2022_paper.html},
  pages = {18802--18812},
}

@inproceedings{hipt,
  title = {Scaling Vision Transformers to Gigapixel Images via Hierarchical Self-Supervised Learning},
  author = {Chen, Richard J. and Chen, Chengkuan and Li, Yicong and Chen, Tiffany Y. and Trister, Andrew D. and Krishnan, Rahul G. and Mahmood, Faisal},
  year = {2022},
  booktitle = {Proceedings of the IEEE/CVF Conference on Computer Vision and Pattern Recognition},
  url = {https://openaccess.thecvf.com/content/CVPR2022/html/Chen_Scaling_Vision_Transformers_to_Gigapixel_Images_via_Hierarchical_Self-Supervised_Learning_CVPR_2022_paper.html},
  pages = {16144--16155},
}

@article{ctranspath,
  title = {Transformer-based unsupervised contrastive learning for histopathological image classification},
  author = {Wang, Xiyue and Yang, Sen and Zhang, Jun and Wang, Minghui and Zhang, Jing and Yang, Wei and Huang, Junzhou and Han, Xiao},
  year = {2022},
  journal = {Medical Image Analysis},
  url = {https://doi.org/10.1016/j.media.2022.102559},
  volume = {81},
  pages = {102559},
  doi = {10.1016/j.media.2022.102559},
}

@article{virchow,
  title = {A foundation model for clinical-grade computational pathology and rare cancers detection},
  author = {Eugene Vorontsov and Alican Bozkurt and Adam Casson and George Shaikovski and Michal Zelechowski and Kristen Severson and Eric Zimmermann and James Hall and Neil Tenenholtz and Nicolo Fusi and Ellen Yang and Philippe Mathieu and Alexander van Eck and Donghun Lee and Julian Viret and Eric Robert and Yi Kan Wang and Jeremy D. Kunz and Matthew C. H. Lee and Jan H. Bernhard and Ran A. Godrich and Gerard Oakley and Ewan Millar and Matthew Hanna and Hannah Wen and Juan A. Retamero and William A. Moye and Razik Yousfi and Christopher Kanan and David S. Klimstra and Brandon Rothrock and Siqi Liu and Thomas J. Fuchs},
  year = {2024},
  journal = {Nature Medicine},
  url = {https://www.nature.com/articles/s41591-024-03141-0},
  volume = {30},
  pages = {2924--2935},
  doi = {10.1038/s41591-024-03141-0},
}

@inproceedings{dino,
  title = {Emerging Properties in Self-Supervised Vision Transformers},
  author = {Caron, Mathilde and Touvron, Hugo and Misra, Ishan and J\'{e}gou, Herv\'{e} and Mairal, Julien and Bojanowski, Piotr and Joulin, Armand},
  year = {2021},
  booktitle = {Proceedings of the IEEE/CVF International Conference on Computer Vision},
  url = {https://openaccess.thecvf.com/content/ICCV2021/html/Caron_Emerging_Properties_in_Self-Supervised_Vision_Transformers_ICCV_2021_paper.html},
  pages = {9650--9660},
}

@article{dinov2,
  title = {{DINOv2}: Learning Robust Visual Features without Supervision},
  author = {Maxime Oquab and Timothée Darcet and Théo Moutakanni and Huy V. Vo and Marc Szafraniec and Vasil Khalidov and Pierre Fernandez and Daniel Haziza and Francisco Massa and Alaaeldin El-Nouby and Mahmoud Assran and Nicolas Ballas and Wojciech Galuba and Russell Howes and Po-Yao Huang and Shang-Wen Li and Ishan Misra and Michael Rabbat and Vasu Sharma and Gabriel Synnaeve and Hu Xu and Hervé Jégou and Julien Mairal and Patrick Labatut and Armand Joulin and Piotr Bojanowski},
  year = {2024},
  journal = {Transactions on Machine Learning Research},
  url = {https://openreview.net/forum?id=a68SUt6zFt},
}

@inproceedings{dcca,
  title = {Deep Canonical Correlation Analysis},
  author = {Andrew, Galen and Arora, Raman and Bilmes, Jeff and Livescu, Karen},
  year = {2013},
  booktitle = {Proceedings of the 30th International Conference on Machine Learning},
  url = {https://proceedings.mlr.press/v28/andrew13.html},
  volume = {28},
  pages = {1247--1255},
}

@inproceedings{cka,
  title = {Similarity of Neural Network Representations Revisited},
  author = {Kornblith, Simon and Norouzi, Mohammad and Lee, Honglak and Hinton, Geoffrey},
  year = {2019},
  booktitle = {Proceedings of the 36th International Conference on Machine Learning},
  url = {https://proceedings.mlr.press/v97/kornblith19a.html},
  volume = {97},
  pages = {3519--3529},
}

@inproceedings{barlow,
  title = {Barlow Twins: Self-Supervised Learning via Redundancy Reduction},
  author = {Zbontar, Jure and Jing, Li and Misra, Ishan and LeCun, Yann and Deny, Stephane},
  year = {2021},
  booktitle = {Proceedings of the 38th International Conference on Machine Learning},
  url = {https://proceedings.mlr.press/v139/zbontar21a.html},
  volume = {139},
  pages = {12310--12320},
}

@inproceedings{dsn,
  title = {Domain Separation Networks},
  author = {Bousmalis, Konstantinos and Trigeorgis, George and Silberman, Nathan and Krishnan, Dilip and Erhan, Dumitru},
  year = {2016},
  booktitle = {Advances in Neural Information Processing Systems},
  url = {https://proceedings.neurips.cc/paper/2016/hash/45fbc6d3e05ebd93369ce542e8f2322d-Abstract.html},
  volume = {29},
  pages = {343--351},
}

@article{switch,
  title = {Switch Transformers: Scaling to Trillion Parameter Models with Simple and Efficient Sparsity},
  author = {Fedus, William and Zoph, Barret and Shazeer, Noam},
  year = {2022},
  journal = {Journal of Machine Learning Research},
  url = {https://jmlr.org/papers/v23/21-0998.html},
  volume = {23},
  number = {120},
  pages = {1--39},
}

@inproceedings{soft_moe,
  title = {From Sparse to Soft Mixtures of Experts},
  author = {Puigcerver, Joan and Riquelme, Carlos and Mustafa, Basil and Houlsby, Neil},
  year = {2024},
  booktitle = {International Conference on Learning Representations},
  url = {https://openreview.net/forum?id=jxpsAj7ltE},
}

@inproceedings{kendall,
  title = {What Uncertainties Do We Need in Bayesian Deep Learning for Computer Vision?},
  author = {Kendall, Alex and Gal, Yarin},
  year = {2017},
  booktitle = {Advances in Neural Information Processing Systems},
  url = {https://proceedings.neurips.cc/paper/2017/hash/2650d6089a6d640c5e85b2b88265dc2b-Abstract.html},
  volume = {30},
}

@inproceedings{calibration,
  title = {On Calibration of Modern Neural Networks},
  author = {Guo, Chuan and Pleiss, Geoff and Sun, Yu and Weinberger, Kilian Q.},
  year = {2017},
  booktitle = {Proceedings of the 34th International Conference on Machine Learning},
  url = {https://proceedings.mlr.press/v70/guo17a.html},
  volume = {70},
  pages = {1321--1330},
}

@article{js,
  title = {Divergence measures based on the Shannon entropy},
  author = {Lin, Jianhua},
  year = {1991},
  journal = {IEEE Transactions on Information Theory},
  url = {https://doi.org/10.1109/18.61115},
  volume = {37},
  number = {1},
  pages = {145--151},
  doi = {10.1109/18.61115},
}

@article{ebrains,
  title = {The Digital Brain Tumour Atlas, an open histopathology resource},
  author = {Roetzer-Pejrimovsky, Thomas and Moser, Anna-Christina and Atli, Baran and Vogel, Clemens Christian and Mercea, Petra A. and Prihoda, Romana and Gelpi, Ellen and Haberler, Christine and Höftberger, Romana and Hainfellner, Johannes A. and Baumann, Bernhard and Langs, Georg and Woehrer, Adelheid},
  year = {2022},
  journal = {Scientific Data},
  url = {https://www.nature.com/articles/s41597-022-01157-0},
  volume = {9},
  pages = {55},
  doi = {10.1038/s41597-022-01157-0},
}

@inproceedings{adamw,
  title = {Decoupled Weight Decay Regularization},
  author = {Loshchilov, Ilya and Hutter, Frank},
  year = {2019},
  booktitle = {International Conference on Learning Representations},
  url = {https://openreview.net/forum?id=Bkg6RiCqY7},
}

@article{kaplan_meier,
  title = {Nonparametric Estimation from Incomplete Observations},
  author = {Kaplan, Edward L. and Meier, Paul},
  year = {1958},
  journal = {Journal of the American Statistical Association},
  url = {https://doi.org/10.1080/01621459.1958.10501452},
  volume = {53},
  number = {282},
  pages = {457--481},
  doi = {10.1080/01621459.1958.10501452},
}

@article{mantel,
  title = {Evaluation of survival data and two new rank order statistics arising in its consideration},
  author = {Mantel, Nathan},
  year = {1966},
  journal = {Cancer Chemotherapy Reports},
  url = {https://pubmed.ncbi.nlm.nih.gov/5910392/},
  volume = {50},
  number = {3},
  pages = {163--170},
}

@article{harrell,
  title = {Evaluating the yield of medical tests},
  author = {Harrell, Jr., Frank E. and Califf, Robert M. and Pryor, David B. and Lee, Kerry L. and Rosati, Robert A.},
  year = {1982},
  journal = {JAMA},
  url = {https://pubmed.ncbi.nlm.nih.gov/7069920/},
  volume = {247},
  number = {18},
  pages = {2543--2546},
  doi = {10.1001/jama.1982.03320430047030},
}

@article{nnet_survival,
  title = {A scalable discrete-time survival model for neural networks},
  author = {Gensheimer, Michael F. and Narasimhan, Balasubramanian},
  year = {2019},
  journal = {PeerJ},
  url = {https://peerj.com/articles/6257/},
  volume = {7},
  pages = {e6257},
  doi = {10.7717/peerj.6257},
}

@article{tsne,
  title = {Visualizing Data using {t-SNE}},
  author = {van der Maaten, Laurens and Hinton, Geoffrey},
  year = {2008},
  journal = {Journal of Machine Learning Research},
  url = {https://jmlr.org/papers/v9/vandermaaten08a.html},
  volume = {9},
  pages = {2579--2605},
}

@misc{logitprod,
  title = {Plug-and-Play Logit Fusion for Heterogeneous Pathology Foundation Models},
  author = {Huang, Gexin and Li, Anqi and Tan, Yusheng and Zhao, Beidi and Wang, Gang and Gao, Zu-Hua and Li, Xiaoxiao},
  year = {2026},
  howpublished = {arXiv:2604.07779},
  url = {https://arxiv.org/abs/2604.07779},
}

@inproceedings{balanced_accuracy,
  title = {The Balanced Accuracy and Its Posterior Distribution},
  author = {Brodersen, Kay H. and Ong, Cheng Soon and Stephan, Klaas E. and Buhmann, Joachim M.},
  year = {2010},
  booktitle = {Proceedings of the 20th International Conference on Pattern Recognition},
  url = {https://kaybrodersen.github.io/publications/Brodersen_2010b_ICPR.pdf},
  pages = {3121--3124},
  doi = {10.1109/ICPR.2010.764},
}
}
\end{document}